\documentclass[conference,letterpaper,10pt]{IEEEtran}
\IEEEoverridecommandlockouts
\usepackage[T1]{fontenc}
\usepackage[utf8]{inputenc}
\usepackage{microtype,amsmath,booktabs,graphicx}
\usepackage[numbers,sort&compress]{natbib}
\usepackage{placeins,float}
\usepackage[hidelinks]{hyperref}
\hypersetup{pdftitle={A Paired Evaluation of Time-Series Foundation Models Under Subject and Class Shift},pdfauthor={Diyari Mohammed Salih}}
\graphicspath{{figures/}}
\makeatletter
\newcommand{\getnum}[2]{\ifcsname #1@#2\endcsname\csname #1@#2\endcsname\else\errmessage{no number for #1 #2}\fi}
\makeatother
\expandafter\def\csname ci@fp/wisdm/knn1/false_window_B\endcsname{[$-$0.05, 0.04]}
\expandafter\def\csname ci@ls/mantis2/bacc/new_patient\endcsname{[$-$0.13, 0.01]}
\expandafter\def\csname ci@ls/mantis2/bacc/new_recording\endcsname{[$-$0.14, $-$0.03]}
\expandafter\def\csname ci@p/wisdm/mantis2/stats/knn1/bacc_B\endcsname{[0.05, 0.12]}
\expandafter\def\csname ci@rp/mitdb/mantis2/5/centre/none/knn1/auroc_new\endcsname{[$-$0.12, 0.29]}
\expandafter\def\csname ci@rp/uored/mantis2/5/centre/none/knn1/auroc_new\endcsname{[$-$0.17, 0.30]}
\expandafter\def\csname ci@u/hust/mantis2/knn1/unk_auroc_new_units\endcsname{[0.18, 0.80]}
\expandafter\def\csname ci@u/wisdm/mantis2/knn1/unk_auroc_new_units\endcsname{[0.66, 0.84]}
\expandafter\def\csname pci@u/hust/mantis2/knn1/false_window_B\endcsname{[82\%, 101\%]}
\expandafter\def\csname pci@u/pu/mantis2/knn1/false_window_B\endcsname{[16\%, 62\%]}
\expandafter\def\csname pci@u/uored/mantis2/knn1/false_window_B\endcsname{[38\%, 78\%]}
\expandafter\def\csname pct@b/mantis2/0/knn1/detected_unit_D\endcsname{15\%}
\expandafter\def\csname pct@b/mantis2/0/knn1/false_window_B\endcsname{19\%}
\expandafter\def\csname pct@b/mantis2/5/knn1/detected_unit_D\endcsname{15\%}
\expandafter\def\csname pct@b/mantis2/5/knn1/false_window_B\endcsname{31\%}
\expandafter\def\csname pct@r/wisdm/mantis2/5/centre/knn1/false_window_B\endcsname{65\%}
\expandafter\def\csname pct@r/wisdm/mantis2/5/none/knn1/false_window_B\endcsname{18\%}
\expandafter\def\csname pct@u/hust/mantis2/knn1/detected_window_D\endcsname{87\%}
\expandafter\def\csname pct@u/hust/mantis2/knn1/false_window_A\endcsname{10\%}
\expandafter\def\csname pct@u/hust/mantis2/knn1/false_window_B\endcsname{92\%}
\expandafter\def\csname pct@u/mitdb/mantis2/knn1/detected_unit_D\endcsname{6\%}
\expandafter\def\csname pct@u/mitdb/mantis2/knn1/detected_window_D\endcsname{51\%}
\expandafter\def\csname pct@u/mitdb/mantis2/knn1/false_window_A\endcsname{13\%}
\expandafter\def\csname pct@u/mitdb/mantis2/knn1/false_window_B\endcsname{38\%}
\expandafter\def\csname pct@u/ptbxl/mantis2/knn1/false_window_A\endcsname{6\%}
\expandafter\def\csname pct@u/ptbxl/mantis2/knn1/false_window_B\endcsname{10\%}
\expandafter\def\csname pct@u/pu/mantis2/knn1/false_window_B\endcsname{39\%}
\expandafter\def\csname pct@u/uored/mantis2/knn1/detected_unit_D\endcsname{20\%}
\expandafter\def\csname pct@u/uored/mantis2/knn1/detected_window_D\endcsname{84\%}
\expandafter\def\csname pct@u/uored/mantis2/knn1/false_window_B\endcsname{58\%}
\expandafter\def\csname pct@u/uored/stats/knn1/false_window_B\endcsname{58\%}
\expandafter\def\csname pct@u/wisdm/mantis2/knn1/detected_unit_D\endcsname{15\%}
\expandafter\def\csname pct@u/wisdm/mantis2/knn1/detected_window_D\endcsname{51\%}
\expandafter\def\csname pct@u/wisdm/mantis2/knn1/false_window_A\endcsname{6\%}
\expandafter\def\csname pct@u/wisdm/mantis2/knn1/false_window_B\endcsname{19\%}
\expandafter\def\csname pct@w/hust/mantis2/1/1/B\endcsname{33\%}
\expandafter\def\csname pct@w/hust/mantis2/15/1/B\endcsname{84\%}
\expandafter\def\csname pct@w/uored/mantis2/1/1/B\endcsname{25\%}
\expandafter\def\csname pct@w/uored/mantis2/15/1/B\endcsname{48\%}
\expandafter\def\csname pct@x/max/detected_unit_D\endcsname{26\%}
\expandafter\def\csname pct@x/max/false_unit_B\endcsname{9\%}
\expandafter\def\csname pct@x/max_all/detected_unit_D\endcsname{26\%}
\expandafter\def\csname pct@x/min/false_unit_B\endcsname{3\%}
\expandafter\def\csname raw@d/hust/mantis2/rose\endcsname{33}
\expandafter\def\csname raw@d/hust/mantis2/units\endcsname{33}
\expandafter\def\csname raw@d/pu/mantis2/rose\endcsname{16}
\expandafter\def\csname raw@d/pu/mantis2/units\endcsname{17}
\expandafter\def\csname raw@d/uored/mantis2/rose\endcsname{20}
\expandafter\def\csname raw@d/uored/mantis2/units\endcsname{20}
\expandafter\def\csname raw@holm/ptbxl/new vs known/mantis2\endcsname{$p=0.244$}
\expandafter\def\csname raw@n/bearings\endcsname{70}
\expandafter\def\csname raw@n/hust/classes\endcsname{7}
\expandafter\def\csname raw@n/hust/records\endcsname{99}
\expandafter\def\csname raw@n/hust/units\endcsname{33}
\expandafter\def\csname raw@n/hust/windows\endcsname{3{,}812}
\expandafter\def\csname raw@n/mitdb/classes\endcsname{4}
\expandafter\def\csname raw@n/mitdb/records\endcsname{44}
\expandafter\def\csname raw@n/mitdb/units\endcsname{43}
\expandafter\def\csname raw@n/mitdb/windows\endcsname{7{,}709}
\expandafter\def\csname raw@n/ptbxl/classes\endcsname{5}
\expandafter\def\csname raw@n/ptbxl/records\endcsname{2{,}872}
\expandafter\def\csname raw@n/ptbxl/units\endcsname{1{,}255}
\expandafter\def\csname raw@n/ptbxl/windows\endcsname{5{,}744}
\expandafter\def\csname raw@n/pu/classes\endcsname{3}
\expandafter\def\csname raw@n/pu/records\endcsname{1{,}356}
\expandafter\def\csname raw@n/pu/units\endcsname{17}
\expandafter\def\csname raw@n/pu/windows\endcsname{5{,}424}
\expandafter\def\csname raw@n/uored/classes\endcsname{5}
\expandafter\def\csname raw@n/uored/records\endcsname{60}
\expandafter\def\csname raw@n/uored/units\endcsname{20}
\expandafter\def\csname raw@n/uored/windows\endcsname{2{,}400}
\expandafter\def\csname raw@n/wisdm/classes\endcsname{18}
\expandafter\def\csname raw@n/wisdm/records\endcsname{912}
\expandafter\def\csname raw@n/wisdm/units\endcsname{51}
\expandafter\def\csname raw@n/wisdm/windows\endcsname{14{,}358}
\expandafter\def\csname raw@o/ptbxl/units\endcsname{7}
\expandafter\def\csname raw@x/clear/d_false_window/ptbxl\endcsname{3}
\expandafter\def\csname raw@x/clear/d_false_window\endcsname{43}
\expandafter\def\csname raw@x/clear/margin_unit\endcsname{2}
\expandafter\def\csname raw@x/clear/margin_window\endcsname{6}
\expandafter\def\csname raw@x/fix/bank/none/auroc_new/n\endcsname{16}
\expandafter\def\csname raw@x/fix/bank/none/auroc_new/up\endcsname{7}
\expandafter\def\csname raw@x/fix/bank/none/false_window_B/down\endcsname{5}
\expandafter\def\csname raw@x/fix/centre/none/auroc_new/n\endcsname{16}
\expandafter\def\csname raw@x/fix/centre/none/false_window_B/up\endcsname{6}
\expandafter\def\csname raw@x/fix/patients\endcsname{736}
\expandafter\def\csname raw@x/pre_acc\endcsname{5}
\expandafter\def\csname raw@x/pre_total\endcsname{18}
\expandafter\def\csname raw@x/pre_worse\endcsname{8}
\expandafter\def\csname raw@x/rise/knn5\endcsname{31}
\expandafter\def\csname raw@x/rise/maha\endcsname{21}
\expandafter\def\csname raw@x/rise/maxprob\endcsname{6}
\expandafter\def\csname raw@x/total/d_false_window\endcsname{72}
\expandafter\def\csname raw@x/total/margin_unit\endcsname{72}
\expandafter\def\csname raw@x/total/margin_window\endcsname{72}
\expandafter\def\csname raw@x/worse/knn5\endcsname{8}
\expandafter\def\csname raw@x/worse/maha\endcsname{6}
\expandafter\def\csname raw@x/worse/maxprob\endcsname{0}
\expandafter\def\csname val@a/hust/mantis2/bacc_A\endcsname{0.89}
\expandafter\def\csname val@a/hust/mantis2/bacc_B\endcsname{0.42}
\expandafter\def\csname val@a/uored/mantis2/bacc_A\endcsname{0.95}
\expandafter\def\csname val@a/uored/mantis2/bacc_B\endcsname{0.78}
\expandafter\def\csname val@fp/wisdm/knn1/false_window_B\endcsname{0.00}
\expandafter\def\csname val@l/mantis2/knn1/new_patient/bacc\endcsname{0.71}
\expandafter\def\csname val@l/mantis2/knn1/same_patient/bacc\endcsname{0.77}
\expandafter\def\csname val@l/mantis2/knn1/same_record/bacc\endcsname{0.85}
\expandafter\def\csname val@ls/mantis2/bacc/new_patient\endcsname{$-$0.06}
\expandafter\def\csname val@ls/mantis2/bacc/new_recording\endcsname{$-$0.08}
\expandafter\def\csname val@o/mitdb/mantis2/other\endcsname{0.68}
\expandafter\def\csname val@o/mitdb/mantis2/same\endcsname{0.99}
\expandafter\def\csname val@o/uored/mantis2/other\endcsname{0.13}
\expandafter\def\csname val@o/wisdm/mantis2/other\endcsname{0.05}
\expandafter\def\csname val@o/wisdm/mantis2/same\endcsname{0.90}
\expandafter\def\csname val@p/wisdm/mantis2/stats/knn1/bacc_B\endcsname{0.09}
\expandafter\def\csname val@r/mitdb/mantis2/10/centre/knn1/auroc_new\endcsname{0.65}
\expandafter\def\csname val@r/uored/mantis2/10/centre/knn1/auroc_new\endcsname{0.80}
\expandafter\def\csname val@rp/mitdb/mantis2/5/centre/none/knn1/auroc_new\endcsname{0.08}
\expandafter\def\csname val@rp/uored/mantis2/5/centre/none/knn1/auroc_new\endcsname{0.07}
\expandafter\def\csname val@u/hust/mantis2/knn1/unk_auroc_new_units\endcsname{0.49}
\expandafter\def\csname val@u/wisdm/mantis2/knn1/unk_auroc_new_units\endcsname{0.75}
\expandafter\def\csname val@x/id_max\endcsname{0.93}
\expandafter\def\csname val@x/id_min\endcsname{0.73}
\expandafter\def\csname val@x/max/unk_auroc_new_units\endcsname{0.77}
\expandafter\def\csname val@x/min/unk_auroc_new_units\endcsname{0.45}
\expandafter\def\csname val@x/rank_max\endcsname{0.80}
\expandafter\def\csname val@x/rank_min\endcsname{0.14}

\newcommand{\val}[1]{\getnum{val}{#1}}
\newcommand{\pct}[1]{\getnum{pct}{#1}}
\newcommand{\ci}[1]{\getnum{ci}{#1}}
\newcommand{\pci}[1]{\getnum{pci}{#1}}
\newcommand{\raw}[1]{\getnum{raw}{#1}}

\title{A Paired Evaluation of Time-Series Foundation\\ Models Under Subject and Class Shift}
\author{\IEEEauthorblockN{Diyari Mohammed Salih}
\IEEEauthorblockA{Independent Researcher\\ diyari.m.salih@gmail.com}}

\begin{document}
\maketitle

\begin{abstract}
Monitoring models are trained on some patients or machines and deployed on others. A detector should generalize to unseen subjects while still flagging classes that were absent from training. This paper evaluates whether representations from time-series foundation models support both requirements. A paired $2\times2$ protocol crosses subject shift (an unseen patient, person or machine) with class shift (an unknown class) for the same trained classifier, on six public datasets of electrocardiograms, human activity and bearing vibration. With a nearest-neighbor score and a threshold calibrated on seen subjects at a nominal false-alarm rate of 5\%, frozen MantisV2 embeddings yield false-alarm rates on unseen subjects of \pct{u/mitdb/mantis2/knn1/false_window_B} on one electrocardiogram dataset and up to \pct{u/hust/mantis2/knn1/false_window_B} on bearings, but the effect is small on a second electrocardiogram dataset. Calibrating on held-out subjects lowers the mean false-alarm rates to between \pct{x/min/false_unit_B} and \pct{x/max/false_unit_B}, but no method then detects more than \pct{x/max/detected_unit_D} of unknown-class samples on average. Compared with randomly initialized counterparts, pretraining leads to a significantly larger rise in false alarms in \raw{x/pre_worse} of \raw{x/pre_total} comparisons and a significantly smaller one in none. Subtracting a short normal reference recording of each subject from its features yields no significant gain in the area under the ROC curve (AUROC) in any of \raw{x/fix/centre/none/auroc_new/n} cases. Adding it to the training neighbors significantly improves AUROC in \raw{x/fix/bank/none/auroc_new/up} of \raw{x/fix/bank/none/auroc_new/n} cases, but not detection at the calibrated threshold. Detectors of unknown classes should therefore be evaluated on unseen subjects, with false-alarm and detection rates reported together.
\end{abstract}

\section{Introduction}

Models that monitor physiological signals or machine condition are trained on one set of subjects and deployed on others. Two types of distribution shift can then occur. Under \emph{subject shift}, the data come from a patient, person or machine that was not in the training set. The term \emph{subject} covers all three, so each bearing is also a subject. Under \emph{class shift}, the data belong to a class that was not in the training set, such as a new type of heartbeat, activity or fault. A reliable detector should be robust to subject shift and sensitive to class shift.

False alarms are costly. In a study of intensive care monitors, 88.8\% of the annotated arrhythmia alarms were false \citep{drew2014}, and frequent false alarms can make staff less responsive to true ones. Missed detections are costly too, so both error rates should be reported.

Time-series foundation models (TSFMs) are attractive feature extractors for this task, because their pretrained representations can be used without training a large model. However, these representations can also encode subject identity. This has been shown for foundation models of brain signals \citep{lin2026identity,kommineni2026}, and \citet{li2026cross} identified features in MOMENT embeddings that predict the source machine with an F-score of about 0.99. If subject identity is strongly encoded, samples from an unseen subject may be mistaken for an unknown class.

The two shifts are often studied separately. For bearing fault diagnosis, performance on bearings seen in training is far higher than on unseen bearings \citep{vieira2026}. Out-of-distribution (OOD) detection for time series is often evaluated by holding out classes within a dataset \citep{gungor2025}, and \citet{lunardi2026} note that such splits assume identical sensing conditions. Handling both shifts together is an active area of research that is still developing. Examples are open-set domain generalization for fault diagnosis \citep{zhao2022,wan2025,zhu2026} and activity recognition with an unseen subject and an unknown activity \citep{cortese2026}. This paper contributes a paired evaluation of TSFM representations to this area.

Four research questions are addressed:
\begin{itemize}
\item \textbf{RQ1:} How often are known classes rejected as unknown when the subject is unseen?
\item \textbf{RQ2:} Does calibration on held-out subjects solve the problem when missed detections are also counted?
\item \textbf{RQ3:} Does pretraining reduce or increase the effect?
\item \textbf{RQ4:} Does a short normal reference recording of the unseen subject mitigate it?
\end{itemize}

The contributions are (1) a paired $2\times2$ evaluation protocol for subject and class shift, applied to six datasets from three domains; (2) a comparison of three TSFMs with their randomly initialized counterparts and with inexpensive baselines; (3) evidence that common OOD scores separate unknown classes from unseen subjects poorly; and (4) a controlled test of reference-based feature correction, with an analysis of why subtraction fails.

\section{Related Work}

\paragraph{Subject shift in physiological signals} \citet{lin2026identity} study frozen representations of three electroencephalogram foundation models. Subject identity dominates the representations on all four of their datasets, and removing it helps when the label varies within a subject. They evaluate on unseen subjects with the same label set as in training, and do not consider unknown classes. In cardiology, a new electrocardiogram (ECG) can be compared with an earlier one of the same patient \citep{sbrollini2019}. The reference-based correction evaluated here follows the same idea.

\paragraph{Subject shift in machine monitoring} \citet{vieira2026} compare bearing-wise splits with splits that leak bearings between training and test, study the number of training bearings, and use three of the bearing datasets considered here. The selection of Paderborn bearings in this paper follows theirs. \citet{chen2026model} show, in theory and on Paderborn data, that false-alarm control on an unseen subject is limited by the number of subjects and not by the number of windows. A threshold from pooled windows gave a false-alarm rate of 0.65 at a nominal 5\%, and they calibrate on held-out subjects instead. Both the finding and the calibration strategy are theirs. They consider healthy data against faults, whereas this paper considers classifiers with several known classes and measures the cost of the strategy in missed unknown classes.

\paragraph{TSFMs as feature extractors} The models evaluated here are MantisV2 \citep{mantis}, MOMENT \citep{moment} and Chronos-2 \citep{chronos2}. \citet{auer2025} report that frozen forecasting models provide strong representations for classification. \citet{jain2026} compare two frozen forecasters with random-weight copies and established classifiers. Pretraining helped on five of six datasets, but the forecasters did not consistently outperform the best baseline without pretraining. \citet{choi2026} report that fine-tuning was needed for satisfactory results on electronic-nose data. \citet{khan2026} use Chronos representations for anomaly detection on datasets that include bearings and ECGs. None of these studies crosses unseen subjects with unknown classes.

\paragraph{Open-set recognition and OOD detection} Rejecting classes that were absent from training is known as open-set recognition \citep{scheirer2013}. Four standard scores are used here: maximum softmax probability \citep{hendrycks2017}, nearest-neighbor distance \citep{sun2022} with two settings, and Mahalanobis distance \citep{lee2018}. For images, full-spectrum OOD detection evaluates semantic shift together with covariate shift in the known classes \citep{yang2022full}. This paper brings this view to time series, where the covariate shift is a change of patient, person or machine.

\paragraph{Combined subject and class shift} Open-set domain generalization trains models to recognize known faults and reject unknown ones in a domain that was not available for training. \citet{zhao2022} propose such a method for unknown working conditions, and \citet{zhu2026} address the same problem with graph learning. \citet{wan2025} report average scores of 84.5\% to 91.4\% on four datasets across working conditions, where the score is the harmonic mean of the accuracies on known and unknown classes. The scores are much lower between machines, for example 60.5\% and 71.3\% on two transfer tasks. \citet{cortese2026} hold out both a subject and an activity for a small CNN on head-mounted sensors, and report AUROC without a fixed threshold. These studies develop or compare detectors under the combined shift. The present paper instead compares seen with unseen subjects for the same model, and measures the cost of threshold calibration for pretrained representations.

\section{Methodology}

\subsection{Paired evaluation protocol}

\begin{figure}[t]
\centering
\includegraphics[width=0.95\linewidth]{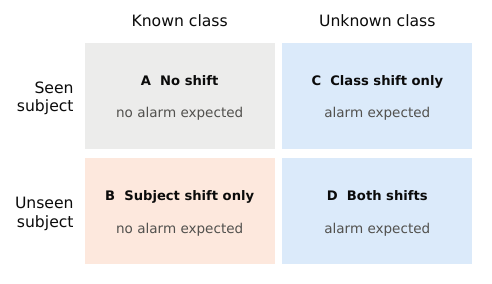}
\caption{Paired $2\times2$ evaluation protocol. The same trained model is evaluated on all four groups. Groups B and D represent deployment on unseen subjects. A useful detector raises no alarm in B and raises one in D.}
\label{fig:concept}
\end{figure}

In each split, about 30\% of the subjects are held out as unseen, and one class is held out as unknown (three for WISDM). The normal class is never held out. The classifier is trained on the known classes of the seen subjects, and the same trained model is evaluated on four groups (Figure~\ref{fig:concept}). Group C is empty for Paderborn and HUST, because each of their bearings has a single condition. For seen subjects, the test windows come from later parts of the same recordings, or from other repeats (Paderborn) or records (PTB-XL), and never from the training windows. The evaluation uses 50 splits per dataset, identical for all methods, so that comparisons are paired.

\subsection{Datasets}

Table~\ref{tab:data} summarizes the datasets, which contain \raw{n/bearings} bearings in total. All inputs have 512 time steps per channel.

\begin{table}[t]
\centering\small
\caption{Summary of the datasets as used. For PTB-XL, only patients with at least two records, and records whose diagnoses fall in a single group, are kept.}
\label{tab:data}
\resizebox{\linewidth}{!}{\begin{tabular}{llrrrr}
\toprule
Dataset & Subject type & Subjects & Recordings & Windows & Classes \\
\midrule
MIT-BIH \citep{mitbih,physionet} & patient & \raw{n/mitdb/units} & \raw{n/mitdb/records} & \raw{n/mitdb/windows} & \raw{n/mitdb/classes} \\
PTB-XL \citep{ptbxl,physionet} & patient & \raw{n/ptbxl/units} & \raw{n/ptbxl/records} & \raw{n/ptbxl/windows} & \raw{n/ptbxl/classes} \\
WISDM \citep{wisdm} & person & \raw{n/wisdm/units} & \raw{n/wisdm/records} & \raw{n/wisdm/windows} & \raw{n/wisdm/classes} \\
Ottawa \citep{uored} & bearing & \raw{n/uored/units} & \raw{n/uored/records} & \raw{n/uored/windows} & \raw{n/uored/classes} \\
Paderborn \citep{paderborn} & bearing & \raw{n/pu/units} & \raw{n/pu/records} & \raw{n/pu/windows} & \raw{n/pu/classes} \\
HUST \citep{hust} & bearing & \raw{n/hust/units} & \raw{n/hust/records} & \raw{n/hust/windows} & \raw{n/hust/classes} \\
\bottomrule
\end{tabular}}
\end{table}

\paragraph{Electrocardiograms} The MIT-BIH data consist of one lead (MLII) in windows of 1.42~s centered on a beat, with at most 100 beats per record and class, and four beat groups. Paced records are excluded, and records 201 and 202 are treated as one subject. The PTB-XL data consist of leads II, V2 and V5, with two windows of 5~s per record.

\paragraph{Human activity} The WISDM data consist of the three axes of the watch accelerometer in windows of 12.8~s.

\paragraph{Bearings} Each window has two channels derived from one accelerometer: the waveform (about 60~ms), and the envelope of the 500~Hz to 10~kHz band over a longer span (about 250~ms). The mean of each recording is removed, because the sensor offset differs between Ottawa recordings and could leak the class. Four Paderborn recordings that are exact duplicates of others are also removed. In HUST, all bearings within a class are of different types, so an unseen bearing is also an unseen type.

\subsection{Representations and classifier}

The three TSFMs are used as frozen feature extractors. Channels are processed independently and their embeddings are concatenated. For each model, three randomly initialized copies are also evaluated, alternated over the splits. The baselines are 32 amplitude and spectral statistics per channel (denoted Statistics), MiniRocket \citep{minirocket}, and a small convolutional neural network (CNN) trained in each split. Each TSFM embedding is also evaluated in concatenation with the statistics. This gives 12 methods in total: three TSFMs, their three randomly initialized counterparts, three concatenations and three baselines. MOMENT normalizes each input and therefore discards the signal amplitude, which the statistics retain. MOMENT was pretrained on data that include MIT-BIH, so its results on that dataset may be affected by data leakage. According to their papers, MantisV2 was pretrained on synthetic data only, and the pretraining corpus of Chronos-2 lists no bearing, ECG or human activity data.

All representations share the same pipeline: standardization, projection to 128 principal components, and logistic regression with balanced class weights. The regularization strength is selected from five values by five-fold cross-validation over training subjects. In a separate experiment, all weights of MantisV2 are fine-tuned with a fixed schedule of 300 steps on Ottawa and WISDM, over the first 20 splits.

\subsection{OOD scores and threshold calibration}

\begin{figure*}[t]
\centering
\includegraphics[width=\linewidth]{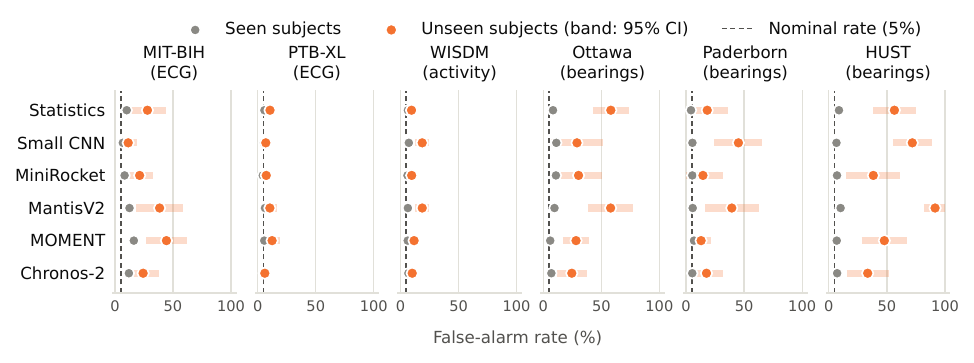}
\caption{False-alarm rates on seen and unseen subjects. Each row is one method. The distance between the gray and the orange marker is the increase in the false-alarm rate when the subject is unseen. Window-level threshold, nearest-neighbor score with $k=1$, mean over 50 splits.}
\label{fig:false}
\end{figure*}

The main OOD score is the distance to the nearest training window ($k=1$) after $\ell_2$ normalization of the feature vectors. This score is reported in the main text because larger $k$ hides the effect when a subject has fewer than $k$ training windows. The other scores are given in Table~\ref{tab:scores}, and the results of all methods in Appendix~\ref{app:full}. A sample is flagged as unknown when its score exceeds a threshold set at a nominal false-alarm rate of 5\%. Two calibration strategies are compared:
\begin{itemize}
\item \textbf{Window-level threshold.} The 95th percentile of the scores of separate calibration windows from the seen subjects.
\item \textbf{Subject-level threshold.} The 95th percentile of the scores of training subjects that are held out in five folds, with all subjects and classes weighted equally. This follows the idea of calibrating on held-out subjects \citep{chen2026model}, but it is a simplified version without a formal guarantee.
\end{itemize}

The \emph{false-alarm rate} is the share of known-class samples flagged as unknown (the false positive rate), and the \emph{detection rate} is the share of unknown-class samples flagged as unknown (the true positive rate). AUROC measures the separation of unknown from known classes across all thresholds.

\subsection{Reference-based feature correction}

The correction assumes that a short reference recording of the normal state is available for each subject: five windows of normal beats on MIT-BIH, of walking on WISDM and of the healthy bearing on Ottawa, and the two windows of the earliest normal record on PTB-XL. The mean reference feature of the subject is subtracted from all its windows, for seen and unseen subjects alike, so that each window is described relative to the normal state of its own subject. The reference windows are excluded from training and evaluation. Two variants are included. In the first, which serves as a control, an unseen subject receives the reference of \emph{another} unseen subject, which should not help. In the second, the features are left unchanged and the reference windows are added as neighbors for that subject. The statistics and the three TSFMs are evaluated on the same type of splits. The experiment requires subjects with a normal state and at least one other class, which excludes Paderborn and HUST and leaves \raw{x/fix/patients} patients of PTB-XL. The method, the comparisons and the outcome measures were fixed before the experiment was run.

\subsection{Statistical analysis}

\begin{figure}[t]
\centering
\includegraphics[width=\linewidth]{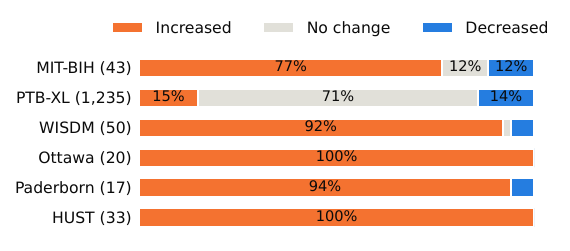}
\caption{Within-subject comparison (MantisV2, $k=5$). Share of subjects whose false-alarm rate increased, did not change or decreased when the subject was unseen instead of seen. The number of subjects is given in parentheses.}
\label{fig:direction}
\end{figure}

\begin{figure*}[t]
\centering
\includegraphics[width=\linewidth]{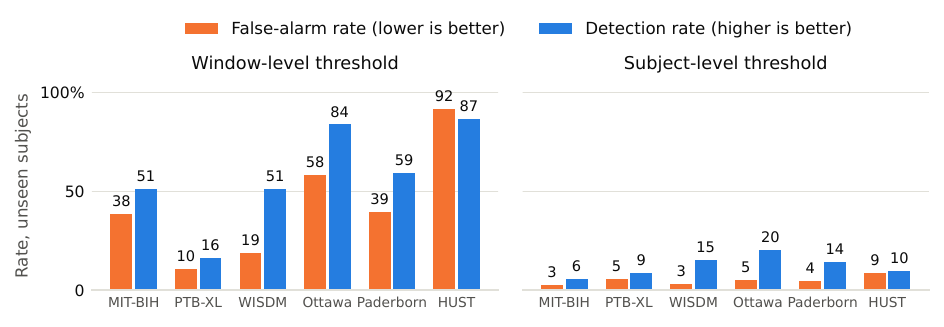}
\caption{False-alarm and detection rates of MantisV2 on unseen subjects, in percent. A good detector has a low false-alarm rate (orange) and a high detection rate (blue). The subject-level threshold reduces false alarms, but most unknown-class samples are then missed.}
\label{fig:tradeoff}
\end{figure*}

Rates are first averaged within each subject and class, so that subjects with many windows do not dominate. Because splits share subjects, they are not independent. Intervals are therefore computed with the corrected resampled $t$ method of \citet{nadeau2003}, which gives wider intervals than the standard method. They are not truncated at 0 or 1. A difference is called significant when its 95\% confidence interval (CI) excludes zero. The intervals are not corrected for multiple comparisons. As a second check, each subject is compared with itself, between splits where it is seen and splits where it is unseen, using a Wilcoxon signed-rank test with Holm correction. These tests treat subjects as independent although they share trained models, so the $p$ values are descriptive.

\section{Results}

\subsection{Subject shift increases false alarms (RQ1)}

Figure~\ref{fig:false} shows the false-alarm rates with the window-level threshold. On MIT-BIH, the false-alarm rate of MantisV2 increases from \pct{u/mitdb/mantis2/knn1/false_window_A} on seen patients to \pct{u/mitdb/mantis2/knn1/false_window_B} on unseen patients. On PTB-XL the increase is small, from \pct{u/ptbxl/mantis2/knn1/false_window_A} to \pct{u/ptbxl/mantis2/knn1/false_window_B}, and on WISDM the rate increases from \pct{u/wisdm/mantis2/knn1/false_window_A} to \pct{u/wisdm/mantis2/knn1/false_window_B}. The effect is largest on bearings. MantisV2 stays at or below \pct{u/hust/mantis2/knn1/false_window_A} on seen bearings, but reaches \pct{u/uored/mantis2/knn1/false_window_B} on Ottawa \pci{u/uored/mantis2/knn1/false_window_B}, \pct{u/pu/mantis2/knn1/false_window_B} on Paderborn \pci{u/pu/mantis2/knn1/false_window_B} and \pct{u/hust/mantis2/knn1/false_window_B} on HUST \pci{u/hust/mantis2/knn1/false_window_B} on unseen bearings (95\% CI in brackets). Over all datasets and methods, the increase is significant in \raw{x/clear/d_false_window} of \raw{x/total/d_false_window} cases, but in only \raw{x/clear/d_false_window/ptbxl} of 12 on PTB-XL.

The effect is not specific to TSFMs. On Ottawa, the statistical baseline reaches \pct{u/uored/stats/knn1/false_window_B}, the same rate as MantisV2. In the within-subject comparison (Figure~\ref{fig:direction}), which uses $k=5$, the false-alarm rate of MantisV2 increases for \raw{d/uored/mantis2/rose} of \raw{d/uored/mantis2/units} bearings on Ottawa, \raw{d/pu/mantis2/rose} of \raw{d/pu/mantis2/units} on Paderborn and \raw{d/hust/mantis2/rose} of \raw{d/hust/mantis2/units} on HUST when the bearing is unseen. After Holm correction, the increase remains significant on all datasets (each $p<0.001$) except PTB-XL (\raw{holm/ptbxl/new vs known/mantis2}).

Classification performance also degrades. On Ottawa and HUST, balanced accuracy is significantly lower on unseen subjects for all 12 methods. For MantisV2 it decreases from \val{a/uored/mantis2/bacc_A} to \val{a/uored/mantis2/bacc_B} and from \val{a/hust/mantis2/bacc_A} to \val{a/hust/mantis2/bacc_B}, respectively. On the other datasets it also decreases, but the difference is rarely significant (Table~\ref{tab:accuracy}).

\subsection{Subject-level calibration reduces detection (RQ2)}

With the subject-level threshold, the mean false-alarm rate on unseen subjects lies between \pct{x/min/false_unit_B} and \pct{x/max/false_unit_B} for all datasets and methods. This reduction comes at the cost of detection (Figure~\ref{fig:tradeoff}). For MantisV2, the detection rate on unseen subjects decreases from \pct{u/mitdb/mantis2/knn1/detected_window_D} to \pct{u/mitdb/mantis2/knn1/detected_unit_D} on MIT-BIH, from \pct{u/uored/mantis2/knn1/detected_window_D} to \pct{u/uored/mantis2/knn1/detected_unit_D} on Ottawa, and from \pct{u/wisdm/mantis2/knn1/detected_window_D} to \pct{u/wisdm/mantis2/knn1/detected_unit_D} on WISDM. No method exceeds a mean detection rate of \pct{x/max/detected_unit_D} on any dataset.

The higher detection rates of the window-level threshold are misleading. On HUST, MantisV2 flags \pct{u/hust/mantis2/knn1/detected_window_D} of unknown-class samples, but also \pct{u/hust/mantis2/knn1/false_window_B} of known-class samples. On unseen subjects, the difference between the detection and false-alarm rates is significant in \raw{x/clear/margin_window} of \raw{x/total/margin_window} cases with the window-level threshold and in \raw{x/clear/margin_unit} of \raw{x/total/margin_unit} with the subject-level threshold, all of them on WISDM. The intervals on the bearing datasets are wide, so this does not show that the difference is zero there.

The AUROC does not depend on a threshold (Table~\ref{tab:main}). On unseen subjects, its mean ranges from \val{x/min/unk_auroc_new_units} to \val{x/max/unk_auroc_new_units}, where 0.5 is chance level. MantisV2 achieves \val{u/wisdm/mantis2/knn1/unk_auroc_new_units} \ci{u/wisdm/mantis2/knn1/unk_auroc_new_units} on WISDM and \val{u/hust/mantis2/knn1/unk_auroc_new_units} \ci{u/hust/mantis2/knn1/unk_auroc_new_units} on HUST. The size of the false-alarm effect depends on the score (Table~\ref{tab:scores}). The increase is significant in \raw{x/rise/knn5} of 72 cases with $k=5$, in \raw{x/rise/maha} with the Mahalanobis distance and in only \raw{x/rise/maxprob} with maximum softmax probability, which also detects fewer unknown samples with the window-level threshold. With the subject-level threshold, no score exceeds a mean detection rate of \pct{x/max_all/detected_unit_D}.

\subsection{Effect of pretraining (RQ3)}

\begin{table}[t]
\centering\small
\caption{Effect of pretraining on the increase in false-alarm rate from seen to unseen subjects: pretrained minus randomly initialized model, with 95\% CI ($k=1$, window-level threshold). Positive values mean a larger increase with pretraining.}
\label{tab:pretraining}
\resizebox{\linewidth}{!}{\begin{tabular}{lccc}
\toprule
Dataset & MantisV2 & MOMENT & Chronos-2 \\
\midrule
MIT-BIH & 0.14 [$-$0.08, 0.36] & 0.17 [$-$0.02, 0.36] & 0.07 [$-$0.08, 0.23] \\
PTB-XL & 0.01 [$-$0.06, 0.09] & 0.06 [$-$0.01, 0.13] & 0.00 [$-$0.05, 0.05] \\
WISDM & 0.10 [0.04, 0.15] & 0.05 [0.02, 0.08] & 0.02 [0.00, 0.04] \\
Ottawa & 0.24 [0.09, 0.39] & 0.20 [0.09, 0.31] & 0.10 [$-$0.03, 0.23] \\
Paderborn & 0.30 [0.12, 0.49] & 0.04 [$-$0.06, 0.14] & 0.09 [$-$0.04, 0.22] \\
HUST & 0.46 [0.30, 0.61] & 0.38 [0.19, 0.56] & 0.20 [0.06, 0.34] \\
\bottomrule
\end{tabular}
}
\end{table}

\begin{table}[t]
\centering\footnotesize\setlength{\tabcolsep}{2pt}
\caption{Frozen and fine-tuned MantisV2 on the same 20 splits, with the paired difference and 95\% CI. BA: balanced accuracy. FAR: false-alarm rate (window-level threshold). DR: detection rate (subject-level threshold).}
\label{tab:finetune}
\begin{tabular*}{\linewidth}{@{\extracolsep{\fill}}llccc@{}}
\toprule
Dataset & Measure & Frozen & Fine-tuned & Difference \\
\midrule
Ottawa & BA, seen & 0.94 & 1.00 & 0.06 [$-$0.01, 0.13] \\
 & BA, unseen & 0.78 & 0.74 & $-$0.04 [$-$0.14, 0.05] \\
 & FAR, unseen & 0.57 & 0.68 & 0.11 [$-$0.18, 0.40] \\
 & DR, unseen & 0.17 & 0.17 & 0.00 [$-$0.20, 0.20] \\
 & AUROC, unseen & 0.73 & 0.77 & 0.04 [$-$0.21, 0.29] \\
WISDM & BA, seen & 0.82 & 0.86 & 0.04 [0.02, 0.06] \\
 & BA, unseen & 0.78 & 0.79 & 0.01 [0.00, 0.02] \\
 & FAR, unseen & 0.19 & 0.19 & 0.00 [$-$0.05, 0.04] \\
 & DR, unseen & 0.17 & 0.14 & $-$0.03 [$-$0.12, 0.06] \\
 & AUROC, unseen & 0.77 & 0.75 & $-$0.01 [$-$0.09, 0.07] \\
\bottomrule
\end{tabular*}

\end{table}

Table~\ref{tab:pretraining} compares each pretrained model with its randomly initialized counterparts. With pretraining, the increase in false alarms is significantly larger in \raw{x/pre_worse} of \raw{x/pre_total} comparisons and significantly smaller in none. For MantisV2, the effect is significant on WISDM and all bearing datasets, but not on the ECG datasets. The number of significant increases is \raw{x/worse/knn5} with $k=5$, \raw{x/worse/maha} with the Mahalanobis distance and \raw{x/worse/maxprob} with maximum softmax probability, so the effect was found only with distance-based scores.

Pretrained representations are not worse in general. Their balanced accuracy on unseen subjects is significantly higher than that of random ones in \raw{x/pre_acc} of \raw{x/pre_total} comparisons, and never significantly lower. A possible explanation is that richer representations also encode more subject-specific information. Consistent with this, methods that encode subject identity more strongly show a larger increase in false alarms: the rank correlation over the 12 methods ranges from \val{x/id_min} to \val{x/id_max} on the five datasets where it can be measured. This is an association and not a causal result, as subject identity was not manipulated directly and the methods are related.

On unseen subjects, no TSFM separates unknown classes significantly better than the statistical baseline on any dataset. In balanced accuracy on unseen subjects, only MantisV2 on WISDM significantly outperforms this baseline (difference \val{p/wisdm/mantis2/stats/knn1/bacc_B} \ci{p/wisdm/mantis2/stats/knn1/bacc_B}).

\paragraph{Fine-tuning} Fine-tuning significantly improves balanced accuracy on seen subjects on WISDM, while the improvement on Ottawa is not significant (Table~\ref{tab:finetune}). On unseen subjects, no significant change is observed in balanced accuracy, false-alarm rate, detection rate or AUROC. The intervals on Ottawa are wide, so a sizeable gain or loss cannot be ruled out. On WISDM they are narrow, with a change in false-alarm rate of \val{fp/wisdm/knn1/false_window_B} \ci{fp/wisdm/knn1/false_window_B}.

\subsection{Effect of a normal reference recording (RQ4)}

\begin{figure*}[t]
\centering
\includegraphics[width=\linewidth]{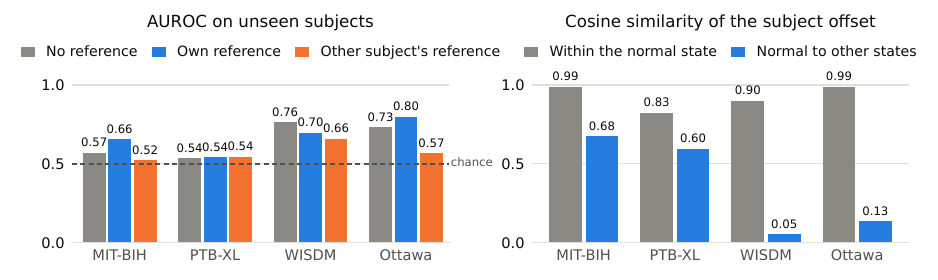}
\caption{Reference-based feature correction (MantisV2). Left: AUROC on unseen subjects without a reference, with the reference of the same subject, and with that of another unseen subject (control). Right: cosine similarity of the subject offset within the normal state and between the normal state and other states.}
\label{fig:remedy}
\end{figure*}

Subtracting the reference yields no significant gain in AUROC or in the detection rate with the subject-level threshold in any of the \raw{x/fix/centre/none/auroc_new/n} cases, which cover four datasets and four methods (Figure~\ref{fig:remedy}, left, and Table~\ref{tab:remedy}). The false-alarm rate with the window-level threshold is significantly higher in \raw{x/fix/centre/none/false_window_B/up} cases and significantly lower in none. The largest increase is observed on WISDM, from \pct{r/wisdm/mantis2/5/none/knn1/false_window_B} to \pct{r/wisdm/mantis2/5/centre/knn1/false_window_B} for MantisV2. The largest gains in AUROC for MantisV2 are \val{rp/mitdb/mantis2/5/centre/none/knn1/auroc_new} \ci{rp/mitdb/mantis2/5/centre/none/knn1/auroc_new} on MIT-BIH and \val{rp/uored/mantis2/5/centre/none/knn1/auroc_new} \ci{rp/uored/mantis2/5/centre/none/knn1/auroc_new} on Ottawa. These intervals are wide, so a useful gain cannot be ruled out. Using ten reference windows instead of five does not improve the AUROC (\val{r/mitdb/mantis2/10/centre/knn1/auroc_new} on MIT-BIH, \val{r/uored/mantis2/10/centre/knn1/auroc_new} on Ottawa).

Adding the reference windows as neighbors is more effective, but only partly. It significantly improves the AUROC in \raw{x/fix/bank/none/auroc_new/up} of \raw{x/fix/bank/none/auroc_new/n} cases and significantly reduces the false-alarm rate with the window-level threshold in \raw{x/fix/bank/none/false_window_B/down}. However, in no case does it significantly reduce the false-alarm rate on known classes other than the reference class, or significantly raise the detection rate with the subject-level threshold.

\paragraph{Why subtraction fails} Subtraction assumes that a subject has the same offset from other subjects in all its states. This assumption was tested after observing the result. For each subject and state, the offset between its mean feature and the mean over all subjects was computed, and its direction was compared between states by cosine similarity (Figure~\ref{fig:remedy}, right). For MantisV2, the offsets of two halves of the normal windows are highly similar (\val{o/mitdb/mantis2/same} on MIT-BIH, \val{o/wisdm/mantis2/same} on WISDM). Between the normal state and other states, the similarity decreases to \val{o/mitdb/mantis2/other} on MIT-BIH, \val{o/uored/mantis2/other} on Ottawa and \val{o/wisdm/mantis2/other} on WISDM. The other classes on Ottawa and WISDM also come from other recordings, which may lower the similarity, and the PTB-XL value is based on only \raw{o/ptbxl/units} patients.

\subsection{Effect of training set size and recording}

\begin{figure}[t]
\centering
\includegraphics[width=\linewidth]{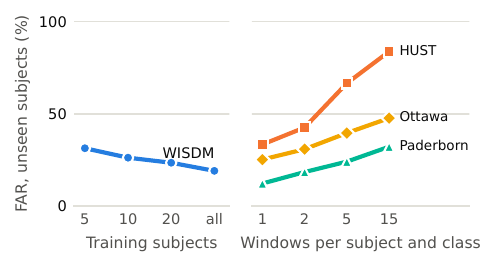}
\caption{False-alarm rate of MantisV2 on unseen subjects (window-level threshold, $k=1$) against the number of training subjects (left) and of windows per subject and class (right).}
\label{fig:more}
\end{figure}

\paragraph{Number of subjects} On WISDM (Figure~\ref{fig:more}, left), the false-alarm rate of MantisV2 on unseen subjects is \pct{b/mantis2/5/knn1/false_window_B} with 5 training subjects and \pct{b/mantis2/0/knn1/false_window_B} with all seen subjects. The detection rate with the subject-level threshold does not improve (\pct{b/mantis2/5/knn1/detected_unit_D} and \pct{b/mantis2/0/knn1/detected_unit_D}).

\paragraph{Number of windows per subject} Adding windows from the same subjects has the opposite effect (Figure~\ref{fig:more}, right). On Ottawa, the false-alarm rate on unseen bearings increases from \pct{w/uored/mantis2/1/1/B} with one training window per subject and class to \pct{w/uored/mantis2/15/1/B} with 15 windows. On HUST, it increases from \pct{w/hust/mantis2/1/1/B} to \pct{w/hust/mantis2/15/1/B}. A likely explanation is that denser training data reduce the nearest-neighbor distance mainly for seen subjects, which lowers the threshold. This is consistent with the finding that the number of subjects matters more than the number of windows \citep{chen2026model}.

\begin{figure}[t]
\centering
\includegraphics[width=0.95\linewidth]{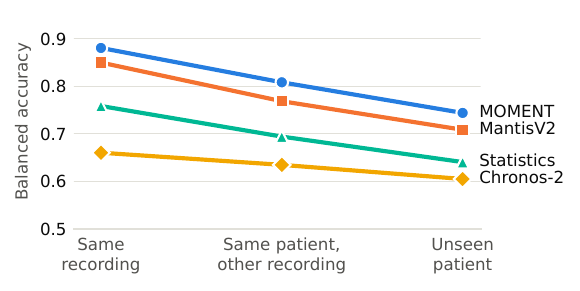}
\caption{Balanced accuracy on PTB-XL for the other half of the training record, another record of the same patient, and unseen patients.}
\label{fig:levels}
\end{figure}

\paragraph{Recording shift and subject shift} In most datasets, a seen subject is evaluated on a recording that also provided training data, so subject shift is confounded with recording shift. With PTB-XL, the two can be separated (Figure~\ref{fig:levels}). For MantisV2, balanced accuracy is \val{l/mantis2/knn1/same_record/bacc} on the same record, \val{l/mantis2/knn1/same_patient/bacc} on another record of the same patient, and \val{l/mantis2/knn1/new_patient/bacc} on unseen patients. The first difference is significant (\val{ls/mantis2/bacc/new_recording} \ci{ls/mantis2/bacc/new_recording}). The second is of similar size but not significant (\val{ls/mantis2/bacc/new_patient} \ci{ls/mantis2/bacc/new_patient}). Part of the gap between seen and unseen subjects, possibly half of it, may therefore be due to the recording and not to the subject. This experiment uses its own splits, so its values are not comparable with the other tables.

\begin{table*}[t]
\centering
\footnotesize\renewcommand{\arraystretch}{1.0}
\caption{MantisV2 and the statistical baseline, nearest-neighbor score with $k=1$, mean over 50 splits. FAR: false-alarm rate. DR: detection rate. AUROC is computed for unknown against known classes on unseen subjects, with 95\% CI.}
\label{tab:main}
\begin{tabular*}{\linewidth}{@{\extracolsep{\fill}}llcccccc@{}}
\toprule
& & \multicolumn{3}{c}{Window-level threshold} & \multicolumn{2}{c}{Subject-level threshold} & \\\cmidrule(lr){3-5}\cmidrule(lr){6-7}
Dataset & Method & FAR, seen & FAR, unseen & DR, unseen & FAR, unseen & DR, unseen & AUROC, unseen \\
\midrule
MIT-BIH & Statistics & 0.10 & 0.28 & 0.27 & 0.03 & 0.03 & 0.52 [0.29, 0.74] \\
 & MantisV2 & 0.13 & 0.38 & 0.51 & 0.03 & 0.06 & 0.57 [0.37, 0.77] \\
PTB-XL & Statistics & 0.06 & 0.11 & 0.12 & 0.05 & 0.06 & 0.54 [0.43, 0.64] \\
 & MantisV2 & 0.06 & 0.10 & 0.16 & 0.05 & 0.09 & 0.60 [0.49, 0.72] \\
WISDM & Statistics & 0.06 & 0.10 & 0.23 & 0.04 & 0.10 & 0.67 [0.52, 0.82] \\
 & MantisV2 & 0.06 & 0.19 & 0.51 & 0.03 & 0.15 & 0.75 [0.66, 0.84] \\
Ottawa & Statistics & 0.08 & 0.58 & 0.83 & 0.06 & 0.26 & 0.75 [0.51, 0.98] \\
 & MantisV2 & 0.10 & 0.58 & 0.84 & 0.05 & 0.20 & 0.73 [0.42, 1.03] \\
Paderborn & Statistics & 0.04 & 0.18 & 0.36 & 0.06 & 0.13 & 0.66 [0.43, 0.89] \\
 & MantisV2 & 0.06 & 0.39 & 0.59 & 0.04 & 0.14 & 0.65 [0.41, 0.90] \\
HUST & Statistics & 0.09 & 0.56 & 0.62 & 0.07 & 0.07 & 0.56 [0.29, 0.83] \\
 & MantisV2 & 0.10 & 0.92 & 0.87 & 0.09 & 0.10 & 0.49 [0.18, 0.80] \\
\bottomrule
\end{tabular*}

\end{table*}

\begin{table*}[t]
\centering
\footnotesize\setlength{\tabcolsep}{2pt}\renewcommand{\arraystretch}{1.05}
\caption{MantisV2 on unseen subjects with each OOD score. F: false-alarm rate (\%). D: detection rate (\%). 1: window-level threshold. 2: subject-level threshold. AUC: AUROC, unknown against known classes.}
\label{tab:scores}
\begin{tabular*}{\linewidth}{@{\extracolsep{\fill}}lcccccccccccccccccccc@{}}
\toprule
 & \multicolumn{5}{c}{Maximum softmax probability} & \multicolumn{5}{c}{Nearest neighbor, $k=1$} & \multicolumn{5}{c}{Nearest neighbor, $k=5$} & \multicolumn{5}{c}{Mahalanobis distance} \\ \cmidrule(lr){2-6}\cmidrule(lr){7-11}\cmidrule(lr){12-16}\cmidrule(lr){17-21}
Dataset & F$_1$ & D$_1$ & F$_2$ & D$_2$ & AUC & F$_1$ & D$_1$ & F$_2$ & D$_2$ & AUC & F$_1$ & D$_1$ & F$_2$ & D$_2$ & AUC & F$_1$ & D$_1$ & F$_2$ & D$_2$ & AUC \\
\midrule
MIT-BIH & 13 & 16 & 5 & 5 & 0.60 & 38 & 51 & 3 & 6 & 0.57 & 27 & 37 & 3 & 3 & 0.58 & 18 & 29 & 3 & 3 & 0.63 \\
PTB-XL & 6 & 6 & 5 & 5 & 0.50 & 10 & 16 & 5 & 9 & 0.60 & 9 & 13 & 5 & 8 & 0.61 & 8 & 16 & 6 & 14 & 0.64 \\
WISDM & 5 & 13 & 4 & 12 & 0.68 & 19 & 51 & 3 & 15 & 0.75 & 12 & 37 & 3 & 14 & 0.75 & 8 & 29 & 3 & 19 & 0.73 \\
Ottawa & 18 & 33 & 4 & 13 & 0.73 & 58 & 84 & 5 & 20 & 0.73 & 48 & 80 & 5 & 19 & 0.73 & 54 & 75 & 1 & 7 & 0.69 \\
Paderborn & 20 & 26 & 8 & 11 & 0.57 & 39 & 59 & 4 & 14 & 0.65 & 37 & 58 & 5 & 18 & 0.66 & 27 & 45 & 2 & 14 & 0.61 \\
HUST & 34 & 36 & 7 & 9 & 0.54 & 92 & 87 & 9 & 10 & 0.49 & 83 & 77 & 9 & 10 & 0.51 & 88 & 88 & 1 & 1 & 0.51 \\
\bottomrule
\end{tabular*}

\end{table*}

\begin{table*}[t]
\centering
\scriptsize\setlength{\tabcolsep}{2pt}\renewcommand{\arraystretch}{1.0}
\caption{Reference-based correction on unseen subjects, nearest-neighbor score with $k=1$. None: no reference. Own: the reference of the subject is subtracted. Other: the reference of another unseen subject is subtracted. Add: the reference windows are added as neighbors.}
\label{tab:remedy}
\begin{tabular*}{\linewidth}{@{\extracolsep{\fill}}llccccccccccccc@{}}
\toprule
& & \multicolumn{4}{c}{FAR (\%), window-level threshold} & \multicolumn{4}{c}{DR (\%), subject-level threshold} & \multicolumn{5}{c}{AUROC} \\\cmidrule(lr){3-6}\cmidrule(lr){7-10}\cmidrule(lr){11-15}
Dataset & Method & None & Own & Other & Add & None & Own & Other & Add & None & Own & Other & Add & Own minus none \\
\midrule
MIT-BIH & Statistics & 27 & 25 & 25 & 19 & 3 & 6 & 3 & 3 & 0.52 & 0.54 & 0.52 & 0.67 & 0.02 [$-$0.16, 0.21] \\
 & MantisV2 & 38 & 48 & 44 & 25 & 5 & 5 & 4 & 8 & 0.57 & 0.66 & 0.52 & 0.66 & 0.08 [$-$0.12, 0.29] \\
 & MOMENT & 41 & 26 & 32 & 33 & 2 & 2 & 2 & 5 & 0.53 & 0.53 & 0.52 & 0.64 & 0.00 [$-$0.25, 0.24] \\
 & Chronos-2 & 24 & 15 & 16 & 23 & 11 & 4 & 5 & 12 & 0.59 & 0.47 & 0.54 & 0.63 & $-$0.12 [$-$0.30, 0.06] \\
PTB-XL & Statistics & 9 & 9 & 6 & 7 & 6 & 3 & 1 & 6 & 0.52 & 0.55 & 0.53 & 0.52 & 0.03 [$-$0.08, 0.13] \\
 & MantisV2 & 11 & 10 & 7 & 8 & 6 & 7 & 3 & 7 & 0.54 & 0.54 & 0.54 & 0.52 & 0.00 [$-$0.09, 0.10] \\
 & MOMENT & 11 & 11 & 12 & 9 & 6 & 6 & 4 & 7 & 0.51 & 0.50 & 0.53 & 0.52 & $-$0.01 [$-$0.14, 0.12] \\
 & Chronos-2 & 5 & 12 & 11 & 5 & 4 & 6 & 4 & 4 & 0.49 & 0.52 & 0.53 & 0.49 & 0.02 [$-$0.05, 0.10] \\
WISDM & Statistics & 9 & 23 & 28 & 9 & 11 & 8 & 9 & 11 & 0.67 & 0.61 & 0.58 & 0.67 & $-$0.06 [$-$0.13, 0.01] \\
 & MantisV2 & 18 & 65 & 75 & 18 & 17 & 12 & 14 & 18 & 0.76 & 0.70 & 0.66 & 0.77 & $-$0.07 [$-$0.14, 0.00] \\
 & MOMENT & 12 & 46 & 49 & 11 & 11 & 7 & 6 & 11 & 0.61 & 0.58 & 0.56 & 0.63 & $-$0.04 [$-$0.11, 0.04] \\
 & Chronos-2 & 10 & 27 & 28 & 10 & 14 & 11 & 11 & 14 & 0.61 & 0.59 & 0.58 & 0.61 & $-$0.02 [$-$0.09, 0.04] \\
Ottawa & Statistics & 60 & 57 & 83 & 53 & 28 & 24 & 20 & 34 & 0.75 & 0.74 & 0.61 & 0.77 & $-$0.01 [$-$0.24, 0.22] \\
 & MantisV2 & 60 & 66 & 88 & 52 & 21 & 18 & 13 & 27 & 0.73 & 0.80 & 0.57 & 0.78 & 0.07 [$-$0.17, 0.30] \\
 & MOMENT & 28 & 33 & 37 & 22 & 15 & 14 & 7 & 19 & 0.60 & 0.63 & 0.56 & 0.67 & 0.02 [$-$0.27, 0.32] \\
 & Chronos-2 & 24 & 39 & 38 & 22 & 5 & 11 & 8 & 8 & 0.53 & 0.53 & 0.50 & 0.57 & 0.00 [$-$0.23, 0.22] \\
\bottomrule
\end{tabular*}

\end{table*}

\section{Discussion}

\paragraph{Interpretation} With distance-based scores, the two thresholds correspond to two operating points on the same unfavorable trade-off: many false alarms or many missed detections. A better approach would need to predict the features of a subject in unrecorded states, or use representations that depend less on subject identity. Methods trained for both shifts, such as open-set domain generalization \citep{wan2025}, are a natural next step and were not evaluated here.

\paragraph{Implications for health data} A model that appears reliable on its training patients may raise many false alarms on unseen ones, and a more conservative threshold may hide this by missing unknown conditions. The ECG classes are heartbeat types and broad diagnostic groups in public data. This study evaluates methods and is not a clinical validation.

\paragraph{Recommendations for evaluation} Future evaluations should (1) evaluate unknown classes on unseen subjects, and not only on subjects seen in training; (2) report false-alarm and detection rates together, for the same subjects; (3) include randomly initialized counterparts and simple statistical baselines; and (4) report the number of subjects, and compute confidence intervals over subjects or subject-wise splits. The ranking of methods should not be assumed to generalize across domains: rank correlations between datasets, computed from balanced accuracy on unseen subjects, range from \val{x/rank_min} to \val{x/rank_max}.

\paragraph{Limitations}
\begin{itemize}
\item The number of bearings is small, so many confidence intervals on the bearing datasets are wide. HUST faults are artificial, and an unseen HUST bearing is also an unseen type. For all bearings, subject shift also includes a new recording and possibly a new mounting, which cannot be separated.
\item All methods detect unknown classes poorly on PTB-XL, so the small effect there is weak evidence.
\item Unknown classes come from the same dataset as the known ones. More distinct faults could be easier to detect.
\item Inputs are limited to 512 time steps and to one sensor or three leads. Fine-tuning is limited to one model, one schedule and two datasets.
\item Only simple uses of a reference recording are evaluated. Learned adaptation may perform better. On Ottawa, the reference and the healthy test windows come from the same recording, which favors the correction.
\item The protocol was revised once after the first results. The score with $k=1$ became the main score, the subject-level threshold was added, the regularization strength was tuned, and duplicate recordings were removed. All experiments were then repeated, and HUST and fine-tuning were added. The reference experiment was planned after the other results were known. The study was not preregistered.
\end{itemize}

\section{Conclusion}

Under paired subject and class shift, samples from unseen subjects are often flagged as unknown, most strongly on bearings. Calibrating the threshold on held-out subjects reduces false alarms, but also removes most detections. Pretraining did not significantly reduce the effect in any comparison and significantly increased it in several with distance-based scores. Subtracting a normal reference recording gave no significant gain. Adding it as neighbors improved AUROC in some cases, but not detection at the subject-level threshold. Detection of unknown classes on unseen subjects is still an open problem.

\section*{Data Availability}
All datasets used in this study are publicly available.

\renewcommand{\bibfont}{\footnotesize}
\bibliographystyle{IEEEtranN}
\bibliography{refs}

\clearpage
\onecolumn
\appendices
\section{Additional Results}
\label{app:full}
Tables~\ref{tab:full} and~\ref{tab:accuracy} report the main OOD score and the balanced accuracy for all 12 methods. FAR: false-alarm rate. DR: detection rate.

\begin{table}[H]
\scriptsize\renewcommand{\arraystretch}{0.9}
\caption{All methods, nearest-neighbor score with $k=1$. Mean over 50 splits, with the standard deviation in parentheses. The first three rate columns use the window-level threshold and the next two the subject-level threshold.}
\label{tab:full}
\begin{tabular*}{\linewidth}{@{\extracolsep{\fill}}llcccccc@{}}
\toprule
Dataset & Method & FAR, seen & FAR, unseen & DR, unseen & FAR, unseen & DR, unseen & AUROC, unseen \\
\midrule
MIT-BIH & Statistics & 0.10 (0.06) & 0.28 (0.12) & 0.27 (0.21) & 0.03 (0.03) & 0.03 (0.07) & 0.52 (0.17) \\
 & Small CNN & 0.07 (0.03) & 0.11 (0.06) & 0.12 (0.11) & 0.03 (0.02) & 0.03 (0.04) & 0.50 (0.14) \\
 & MiniRocket & 0.08 (0.05) & 0.21 (0.09) & 0.22 (0.17) & 0.03 (0.03) & 0.05 (0.08) & 0.45 (0.14) \\
 & MantisV2 & 0.13 (0.07) & 0.38 (0.15) & 0.51 (0.25) & 0.03 (0.02) & 0.06 (0.08) & 0.57 (0.15) \\
 & MOMENT & 0.16 (0.07) & 0.44 (0.13) & 0.47 (0.23) & 0.03 (0.03) & 0.02 (0.03) & 0.53 (0.16) \\
 & Chronos-2 & 0.12 (0.05) & 0.24 (0.10) & 0.30 (0.17) & 0.05 (0.03) & 0.11 (0.11) & 0.59 (0.11) \\
 & MantisV2 + statistics & 0.10 (0.05) & 0.37 (0.12) & 0.43 (0.27) & 0.04 (0.03) & 0.03 (0.06) & 0.52 (0.18) \\
 & MOMENT + statistics & 0.16 (0.08) & 0.45 (0.13) & 0.44 (0.27) & 0.03 (0.03) & 0.03 (0.06) & 0.53 (0.19) \\
 & Chronos-2 + statistics & 0.14 (0.07) & 0.33 (0.11) & 0.39 (0.24) & 0.04 (0.03) & 0.04 (0.06) & 0.59 (0.15) \\
 & MantisV2, random & 0.12 (0.03) & 0.24 (0.10) & 0.29 (0.19) & 0.05 (0.04) & 0.06 (0.08) & 0.58 (0.13) \\
 & MOMENT, random & 0.11 (0.07) & 0.22 (0.10) & 0.28 (0.20) & 0.04 (0.04) & 0.04 (0.05) & 0.61 (0.17) \\
 & Chronos-2, random & 0.07 (0.03) & 0.12 (0.05) & 0.12 (0.10) & 0.03 (0.02) & 0.02 (0.02) & 0.55 (0.15) \\
\midrule
PTB-XL & Statistics & 0.06 (0.02) & 0.11 (0.03) & 0.12 (0.06) & 0.05 (0.02) & 0.06 (0.03) & 0.54 (0.08) \\
 & Small CNN & 0.05 (0.02) & 0.07 (0.04) & 0.08 (0.04) & 0.04 (0.03) & 0.05 (0.03) & 0.55 (0.08) \\
 & MiniRocket & 0.04 (0.02) & 0.07 (0.03) & 0.08 (0.04) & 0.04 (0.02) & 0.04 (0.03) & 0.48 (0.05) \\
 & MantisV2 & 0.06 (0.02) & 0.10 (0.05) & 0.16 (0.08) & 0.05 (0.03) & 0.09 (0.06) & 0.60 (0.08) \\
 & MOMENT & 0.06 (0.02) & 0.12 (0.05) & 0.20 (0.09) & 0.05 (0.02) & 0.09 (0.05) & 0.61 (0.11) \\
 & Chronos-2 & 0.05 (0.02) & 0.06 (0.02) & 0.07 (0.04) & 0.05 (0.02) & 0.05 (0.04) & 0.53 (0.05) \\
 & MantisV2 + statistics & 0.06 (0.02) & 0.10 (0.04) & 0.14 (0.06) & 0.05 (0.03) & 0.06 (0.04) & 0.57 (0.08) \\
 & MOMENT + statistics & 0.06 (0.02) & 0.12 (0.04) & 0.17 (0.07) & 0.05 (0.02) & 0.08 (0.04) & 0.55 (0.09) \\
 & Chronos-2 + statistics & 0.05 (0.02) & 0.07 (0.03) & 0.08 (0.03) & 0.04 (0.02) & 0.04 (0.03) & 0.53 (0.06) \\
 & MantisV2, random & 0.06 (0.02) & 0.09 (0.04) & 0.10 (0.05) & 0.05 (0.02) & 0.06 (0.04) & 0.56 (0.06) \\
 & MOMENT, random & 0.06 (0.02) & 0.06 (0.02) & 0.11 (0.08) & 0.05 (0.02) & 0.09 (0.07) & 0.57 (0.10) \\
 & Chronos-2, random & 0.05 (0.01) & 0.06 (0.02) & 0.07 (0.04) & 0.04 (0.02) & 0.04 (0.03) & 0.53 (0.07) \\
\midrule
WISDM & Statistics & 0.06 (0.01) & 0.10 (0.02) & 0.23 (0.10) & 0.04 (0.01) & 0.10 (0.06) & 0.67 (0.11) \\
 & Small CNN & 0.07 (0.01) & 0.19 (0.05) & 0.43 (0.14) & 0.04 (0.02) & 0.14 (0.08) & 0.66 (0.10) \\
 & MiniRocket & 0.06 (0.01) & 0.10 (0.02) & 0.12 (0.10) & 0.05 (0.01) & 0.05 (0.05) & 0.57 (0.09) \\
 & MantisV2 & 0.06 (0.01) & 0.19 (0.05) & 0.51 (0.13) & 0.03 (0.01) & 0.15 (0.11) & 0.75 (0.07) \\
 & MOMENT & 0.06 (0.01) & 0.12 (0.02) & 0.26 (0.12) & 0.04 (0.01) & 0.11 (0.08) & 0.63 (0.12) \\
 & Chronos-2 & 0.07 (0.01) & 0.10 (0.01) & 0.22 (0.11) & 0.04 (0.01) & 0.13 (0.08) & 0.61 (0.10) \\
 & MantisV2 + statistics & 0.07 (0.01) & 0.15 (0.03) & 0.41 (0.11) & 0.03 (0.01) & 0.12 (0.07) & 0.73 (0.09) \\
 & MOMENT + statistics & 0.06 (0.01) & 0.12 (0.03) & 0.32 (0.13) & 0.04 (0.01) & 0.14 (0.06) & 0.67 (0.12) \\
 & Chronos-2 + statistics & 0.07 (0.01) & 0.10 (0.02) & 0.28 (0.11) & 0.04 (0.01) & 0.14 (0.07) & 0.69 (0.10) \\
 & MantisV2, random & 0.04 (0.01) & 0.07 (0.02) & 0.17 (0.09) & 0.03 (0.01) & 0.08 (0.06) & 0.62 (0.09) \\
 & MOMENT, random & 0.05 (0.01) & 0.06 (0.01) & 0.08 (0.06) & 0.04 (0.01) & 0.06 (0.05) & 0.55 (0.08) \\
 & Chronos-2, random & 0.04 (0.01) & 0.06 (0.01) & 0.09 (0.05) & 0.04 (0.01) & 0.06 (0.03) & 0.58 (0.12) \\
\midrule
Ottawa & Statistics & 0.08 (0.02) & 0.58 (0.12) & 0.83 (0.22) & 0.06 (0.06) & 0.26 (0.30) & 0.75 (0.17) \\
 & Small CNN & 0.11 (0.07) & 0.29 (0.17) & 0.51 (0.32) & 0.08 (0.08) & 0.13 (0.18) & 0.70 (0.15) \\
 & MiniRocket & 0.11 (0.04) & 0.30 (0.15) & 0.37 (0.34) & 0.07 (0.07) & 0.13 (0.23) & 0.64 (0.19) \\
 & MantisV2 & 0.10 (0.06) & 0.58 (0.15) & 0.84 (0.25) & 0.05 (0.06) & 0.20 (0.33) & 0.73 (0.23) \\
 & MOMENT & 0.06 (0.02) & 0.28 (0.08) & 0.43 (0.27) & 0.04 (0.03) & 0.15 (0.24) & 0.61 (0.19) \\
 & Chronos-2 & 0.07 (0.02) & 0.25 (0.10) & 0.31 (0.21) & 0.04 (0.05) & 0.05 (0.07) & 0.52 (0.18) \\
 & MantisV2 + statistics & 0.15 (0.04) & 0.68 (0.11) & 0.91 (0.17) & 0.06 (0.07) & 0.24 (0.32) & 0.77 (0.21) \\
 & MOMENT + statistics & 0.10 (0.02) & 0.60 (0.11) & 0.81 (0.25) & 0.06 (0.07) & 0.21 (0.27) & 0.70 (0.18) \\
 & Chronos-2 + statistics & 0.06 (0.02) & 0.47 (0.11) & 0.69 (0.25) & 0.06 (0.07) & 0.13 (0.14) & 0.68 (0.16) \\
 & MantisV2, random & 0.06 (0.02) & 0.30 (0.14) & 0.56 (0.30) & 0.05 (0.05) & 0.11 (0.16) & 0.69 (0.18) \\
 & MOMENT, random & 0.06 (0.02) & 0.08 (0.03) & 0.12 (0.08) & 0.04 (0.02) & 0.06 (0.06) & 0.57 (0.08) \\
 & Chronos-2, random & 0.06 (0.02) & 0.14 (0.05) & 0.20 (0.17) & 0.04 (0.02) & 0.08 (0.11) & 0.54 (0.19) \\
\midrule
Paderborn & Statistics & 0.04 (0.01) & 0.18 (0.13) & 0.36 (0.22) & 0.06 (0.08) & 0.13 (0.20) & 0.66 (0.17) \\
 & Small CNN & 0.05 (0.02) & 0.45 (0.15) & 0.51 (0.21) & 0.06 (0.09) & 0.09 (0.15) & 0.53 (0.15) \\
 & MiniRocket & 0.05 (0.01) & 0.15 (0.13) & 0.16 (0.13) & 0.05 (0.09) & 0.04 (0.08) & 0.51 (0.12) \\
 & MantisV2 & 0.06 (0.01) & 0.39 (0.17) & 0.59 (0.23) & 0.04 (0.08) & 0.14 (0.22) & 0.65 (0.18) \\
 & MOMENT & 0.07 (0.01) & 0.13 (0.06) & 0.31 (0.16) & 0.04 (0.03) & 0.15 (0.11) & 0.63 (0.13) \\
 & Chronos-2 & 0.05 (0.01) & 0.18 (0.10) & 0.30 (0.17) & 0.06 (0.08) & 0.12 (0.09) & 0.61 (0.13) \\
 & MantisV2 + statistics & 0.05 (0.01) & 0.32 (0.16) & 0.52 (0.23) & 0.06 (0.11) & 0.13 (0.21) & 0.67 (0.19) \\
 & MOMENT + statistics & 0.05 (0.01) & 0.19 (0.10) & 0.40 (0.23) & 0.05 (0.07) & 0.19 (0.20) & 0.66 (0.17) \\
 & Chronos-2 + statistics & 0.04 (0.01) & 0.23 (0.13) & 0.39 (0.19) & 0.06 (0.09) & 0.12 (0.14) & 0.65 (0.15) \\
 & MantisV2, random & 0.06 (0.01) & 0.09 (0.06) & 0.17 (0.17) & 0.04 (0.04) & 0.11 (0.16) & 0.56 (0.16) \\
 & MOMENT, random & 0.04 (0.01) & 0.07 (0.03) & 0.09 (0.04) & 0.04 (0.02) & 0.05 (0.03) & 0.52 (0.07) \\
 & Chronos-2, random & 0.05 (0.01) & 0.08 (0.03) & 0.10 (0.07) & 0.03 (0.02) & 0.05 (0.05) & 0.50 (0.10) \\
\midrule
HUST & Statistics & 0.09 (0.02) & 0.56 (0.14) & 0.62 (0.29) & 0.07 (0.09) & 0.07 (0.16) & 0.56 (0.20) \\
 & Small CNN & 0.07 (0.02) & 0.72 (0.12) & 0.78 (0.21) & 0.06 (0.06) & 0.04 (0.07) & 0.54 (0.16) \\
 & MiniRocket & 0.07 (0.01) & 0.38 (0.17) & 0.36 (0.32) & 0.05 (0.07) & 0.02 (0.08) & 0.53 (0.16) \\
 & MantisV2 & 0.10 (0.02) & 0.92 (0.07) & 0.87 (0.18) & 0.09 (0.11) & 0.10 (0.21) & 0.49 (0.23) \\
 & MOMENT & 0.07 (0.01) & 0.48 (0.15) & 0.54 (0.29) & 0.06 (0.07) & 0.10 (0.16) & 0.54 (0.20) \\
 & Chronos-2 & 0.07 (0.02) & 0.33 (0.13) & 0.41 (0.33) & 0.06 (0.06) & 0.06 (0.13) & 0.53 (0.21) \\
 & MantisV2 + statistics & 0.10 (0.02) & 0.79 (0.12) & 0.79 (0.22) & 0.08 (0.10) & 0.10 (0.20) & 0.54 (0.22) \\
 & MOMENT + statistics & 0.08 (0.02) & 0.60 (0.13) & 0.66 (0.29) & 0.07 (0.08) & 0.11 (0.20) & 0.57 (0.21) \\
 & Chronos-2 + statistics & 0.08 (0.02) & 0.45 (0.14) & 0.52 (0.34) & 0.07 (0.09) & 0.07 (0.17) & 0.55 (0.21) \\
 & MantisV2, random & 0.09 (0.02) & 0.44 (0.14) & 0.53 (0.30) & 0.06 (0.07) & 0.09 (0.18) & 0.57 (0.19) \\
 & MOMENT, random & 0.06 (0.01) & 0.09 (0.03) & 0.08 (0.06) & 0.04 (0.02) & 0.04 (0.03) & 0.50 (0.07) \\
 & Chronos-2, random & 0.07 (0.01) & 0.13 (0.07) & 0.15 (0.16) & 0.05 (0.03) & 0.05 (0.07) & 0.52 (0.20) \\
\bottomrule
\end{tabular*}

\end{table}

\clearpage
\begin{table}[H]
\scriptsize\renewcommand{\arraystretch}{0.99}
\caption{Balanced accuracy on known classes for seen and unseen subjects, the difference with its 95\% CI, and the classification AUROC and expected calibration error on unseen subjects.}
\label{tab:accuracy}
\begin{tabular*}{\linewidth}{@{\extracolsep{\fill}}llccccc@{}}
\toprule
Dataset & Method & Seen subjects & Unseen subjects & Difference & AUROC, unseen & Calibration error, unseen \\
\midrule
MIT-BIH & Statistics & 0.65 (0.09) & 0.54 (0.13) & $-$0.11 [$-$0.30, 0.08] & 0.74 (0.13) & 0.16 (0.09) \\
 & Small CNN & 0.75 (0.10) & 0.53 (0.10) & $-$0.22 [$-$0.39, $-$0.05] & 0.71 (0.15) & 0.16 (0.09) \\
 & MiniRocket & 0.78 (0.10) & 0.59 (0.14) & $-$0.18 [$-$0.43, 0.06] & 0.77 (0.15) & 0.13 (0.09) \\
 & MantisV2 & 0.78 (0.09) & 0.66 (0.14) & $-$0.12 [$-$0.34, 0.10] & 0.82 (0.13) & 0.14 (0.11) \\
 & MOMENT & 0.74 (0.10) & 0.57 (0.12) & $-$0.17 [$-$0.36, 0.03] & 0.76 (0.11) & 0.15 (0.08) \\
 & Chronos-2 & 0.76 (0.07) & 0.64 (0.12) & $-$0.12 [$-$0.35, 0.11] & 0.82 (0.11) & 0.10 (0.07) \\
 & MantisV2 + statistics & 0.78 (0.08) & 0.64 (0.14) & $-$0.14 [$-$0.36, 0.09] & 0.81 (0.13) & 0.15 (0.10) \\
 & MOMENT + statistics & 0.74 (0.08) & 0.58 (0.12) & $-$0.16 [$-$0.34, 0.02] & 0.77 (0.13) & 0.16 (0.09) \\
 & Chronos-2 + statistics & 0.78 (0.09) & 0.63 (0.14) & $-$0.15 [$-$0.35, 0.06] & 0.82 (0.11) & 0.12 (0.07) \\
 & MantisV2, random & 0.76 (0.08) & 0.59 (0.13) & $-$0.17 [$-$0.37, 0.03] & 0.78 (0.13) & 0.11 (0.09) \\
 & MOMENT, random & 0.78 (0.09) & 0.63 (0.13) & $-$0.15 [$-$0.36, 0.07] & 0.80 (0.12) & 0.12 (0.09) \\
 & Chronos-2, random & 0.68 (0.10) & 0.56 (0.11) & $-$0.13 [$-$0.31, 0.05] & 0.74 (0.12) & 0.13 (0.08) \\
\midrule
PTB-XL & Statistics & 0.62 (0.05) & 0.58 (0.06) & $-$0.05 [$-$0.14, 0.05] & 0.81 (0.05) & 0.08 (0.04) \\
 & Small CNN & 0.66 (0.06) & 0.60 (0.06) & $-$0.06 [$-$0.14, 0.02] & 0.85 (0.03) & 0.17 (0.05) \\
 & MiniRocket & 0.70 (0.05) & 0.65 (0.06) & $-$0.05 [$-$0.14, 0.04] & 0.86 (0.04) & 0.08 (0.04) \\
 & MantisV2 & 0.67 (0.05) & 0.64 (0.06) & $-$0.04 [$-$0.12, 0.05] & 0.85 (0.04) & 0.10 (0.06) \\
 & MOMENT & 0.65 (0.07) & 0.60 (0.08) & $-$0.05 [$-$0.13, 0.04] & 0.83 (0.05) & 0.10 (0.06) \\
 & Chronos-2 & 0.58 (0.06) & 0.55 (0.07) & $-$0.03 [$-$0.11, 0.06] & 0.79 (0.04) & 0.08 (0.04) \\
 & MantisV2 + statistics & 0.66 (0.06) & 0.62 (0.07) & $-$0.04 [$-$0.14, 0.06] & 0.85 (0.04) & 0.08 (0.05) \\
 & MOMENT + statistics & 0.67 (0.06) & 0.63 (0.07) & $-$0.04 [$-$0.12, 0.04] & 0.85 (0.04) & 0.08 (0.05) \\
 & Chronos-2 + statistics & 0.62 (0.05) & 0.58 (0.06) & $-$0.04 [$-$0.12, 0.04] & 0.82 (0.04) & 0.08 (0.05) \\
 & MantisV2, random & 0.63 (0.05) & 0.59 (0.06) & $-$0.04 [$-$0.12, 0.04] & 0.83 (0.04) & 0.06 (0.03) \\
 & MOMENT, random & 0.42 (0.05) & 0.41 (0.06) & $-$0.01 [$-$0.08, 0.07] & 0.66 (0.05) & 0.11 (0.06) \\
 & Chronos-2, random & 0.57 (0.06) & 0.54 (0.07) & $-$0.03 [$-$0.11, 0.05] & 0.77 (0.05) & 0.08 (0.04) \\
\midrule
WISDM & Statistics & 0.71 (0.03) & 0.68 (0.04) & $-$0.04 [$-$0.11, 0.04] & 0.95 (0.01) & 0.08 (0.05) \\
 & Small CNN & 0.81 (0.03) & 0.68 (0.06) & $-$0.14 [$-$0.23, $-$0.05] & 0.93 (0.03) & 0.12 (0.06) \\
 & MiniRocket & 0.81 (0.02) & 0.73 (0.05) & $-$0.07 [$-$0.16, 0.01] & 0.96 (0.01) & 0.06 (0.02) \\
 & MantisV2 & 0.83 (0.03) & 0.77 (0.05) & $-$0.06 [$-$0.15, 0.02] & 0.97 (0.01) & 0.07 (0.02) \\
 & MOMENT & 0.74 (0.03) & 0.68 (0.05) & $-$0.05 [$-$0.13, 0.02] & 0.95 (0.02) & 0.05 (0.03) \\
 & Chronos-2 & 0.72 (0.03) & 0.69 (0.04) & $-$0.03 [$-$0.10, 0.04] & 0.95 (0.02) & 0.06 (0.03) \\
 & MantisV2 + statistics & 0.81 (0.03) & 0.76 (0.05) & $-$0.05 [$-$0.13, 0.03] & 0.97 (0.01) & 0.08 (0.03) \\
 & MOMENT + statistics & 0.77 (0.03) & 0.72 (0.04) & $-$0.05 [$-$0.12, 0.02] & 0.96 (0.01) & 0.05 (0.03) \\
 & Chronos-2 + statistics & 0.75 (0.03) & 0.72 (0.05) & $-$0.03 [$-$0.11, 0.04] & 0.96 (0.01) & 0.08 (0.04) \\
 & MantisV2, random & 0.75 (0.02) & 0.71 (0.05) & $-$0.05 [$-$0.13, 0.04] & 0.96 (0.02) & 0.06 (0.02) \\
 & MOMENT, random & 0.44 (0.03) & 0.44 (0.04) & 0.00 [$-$0.07, 0.06] & 0.87 (0.03) & 0.05 (0.03) \\
 & Chronos-2, random & 0.60 (0.03) & 0.57 (0.04) & $-$0.03 [$-$0.10, 0.04] & 0.91 (0.03) & 0.06 (0.02) \\
\midrule
Ottawa & Statistics & 0.95 (0.05) & 0.76 (0.10) & $-$0.19 [$-$0.32, $-$0.06] & 0.93 (0.05) & 0.19 (0.13) \\
 & Small CNN & 0.93 (0.06) & 0.68 (0.12) & $-$0.25 [$-$0.40, $-$0.10] & 0.86 (0.09) & 0.26 (0.07) \\
 & MiniRocket & 0.89 (0.10) & 0.62 (0.10) & $-$0.27 [$-$0.44, $-$0.10] & 0.87 (0.06) & 0.18 (0.08) \\
 & MantisV2 & 0.95 (0.05) & 0.78 (0.10) & $-$0.16 [$-$0.32, $-$0.01] & 0.96 (0.03) & 0.27 (0.16) \\
 & MOMENT & 0.93 (0.06) & 0.70 (0.08) & $-$0.23 [$-$0.35, $-$0.11] & 0.89 (0.05) & 0.17 (0.07) \\
 & Chronos-2 & 0.92 (0.06) & 0.68 (0.10) & $-$0.25 [$-$0.39, $-$0.10] & 0.89 (0.05) & 0.17 (0.08) \\
 & MantisV2 + statistics & 0.96 (0.04) & 0.79 (0.09) & $-$0.18 [$-$0.31, $-$0.05] & 0.96 (0.03) & 0.22 (0.14) \\
 & MOMENT + statistics & 0.95 (0.06) & 0.75 (0.09) & $-$0.19 [$-$0.34, $-$0.05] & 0.93 (0.04) & 0.20 (0.12) \\
 & Chronos-2 + statistics & 0.96 (0.05) & 0.73 (0.11) & $-$0.23 [$-$0.38, $-$0.07] & 0.93 (0.04) & 0.18 (0.10) \\
 & MantisV2, random & 0.92 (0.07) & 0.75 (0.10) & $-$0.17 [$-$0.33, $-$0.01] & 0.94 (0.05) & 0.19 (0.11) \\
 & MOMENT, random & 0.73 (0.07) & 0.58 (0.08) & $-$0.16 [$-$0.31, $-$0.01] & 0.81 (0.06) & 0.17 (0.09) \\
 & Chronos-2, random & 0.87 (0.08) & 0.66 (0.08) & $-$0.21 [$-$0.36, $-$0.05] & 0.88 (0.04) & 0.20 (0.11) \\
\midrule
Paderborn & Statistics & 0.91 (0.06) & 0.74 (0.14) & $-$0.16 [$-$0.36, 0.03] & 0.85 (0.13) & 0.14 (0.08) \\
 & Small CNN & 0.99 (0.01) & 0.77 (0.18) & $-$0.23 [$-$0.47, 0.01] & 0.83 (0.21) & 0.14 (0.12) \\
 & MiniRocket & 0.95 (0.07) & 0.74 (0.16) & $-$0.21 [$-$0.41, $-$0.02] & 0.80 (0.20) & 0.15 (0.12) \\
 & MantisV2 & 0.96 (0.06) & 0.77 (0.17) & $-$0.19 [$-$0.39, 0.01] & 0.84 (0.20) & 0.11 (0.09) \\
 & MOMENT & 0.91 (0.06) & 0.70 (0.12) & $-$0.21 [$-$0.40, $-$0.01] & 0.78 (0.15) & 0.17 (0.08) \\
 & Chronos-2 & 0.94 (0.05) & 0.76 (0.16) & $-$0.18 [$-$0.37, 0.01] & 0.86 (0.15) & 0.12 (0.09) \\
 & MantisV2 + statistics & 0.94 (0.06) & 0.76 (0.15) & $-$0.18 [$-$0.37, 0.02] & 0.86 (0.15) & 0.12 (0.09) \\
 & MOMENT + statistics & 0.92 (0.06) & 0.72 (0.13) & $-$0.20 [$-$0.39, $-$0.02] & 0.84 (0.13) & 0.15 (0.07) \\
 & Chronos-2 + statistics & 0.93 (0.06) & 0.75 (0.14) & $-$0.18 [$-$0.38, 0.02] & 0.86 (0.13) & 0.15 (0.08) \\
 & MantisV2, random & 0.90 (0.06) & 0.72 (0.14) & $-$0.18 [$-$0.40, 0.04] & 0.81 (0.19) & 0.14 (0.10) \\
 & MOMENT, random & 0.85 (0.06) & 0.69 (0.13) & $-$0.17 [$-$0.36, 0.03] & 0.76 (0.17) & 0.15 (0.09) \\
 & Chronos-2, random & 0.94 (0.06) & 0.74 (0.16) & $-$0.20 [$-$0.39, $-$0.02] & 0.80 (0.20) & 0.13 (0.10) \\
\midrule
HUST & Statistics & 0.79 (0.11) & 0.46 (0.10) & $-$0.33 [$-$0.55, $-$0.11] & 0.80 (0.06) & 0.20 (0.11) \\
 & Small CNN & 0.98 (0.02) & 0.40 (0.10) & $-$0.58 [$-$0.71, $-$0.44] & 0.73 (0.07) & 0.27 (0.17) \\
 & MiniRocket & 0.76 (0.19) & 0.42 (0.12) & $-$0.33 [$-$0.63, $-$0.03] & 0.77 (0.07) & 0.24 (0.12) \\
 & MantisV2 & 0.89 (0.11) & 0.42 (0.11) & $-$0.47 [$-$0.67, $-$0.27] & 0.79 (0.07) & 0.24 (0.12) \\
 & MOMENT & 0.81 (0.12) & 0.39 (0.10) & $-$0.42 [$-$0.64, $-$0.20] & 0.72 (0.07) & 0.26 (0.16) \\
 & Chronos-2 & 0.77 (0.13) & 0.45 (0.10) & $-$0.32 [$-$0.55, $-$0.10] & 0.76 (0.07) & 0.20 (0.12) \\
 & MantisV2 + statistics & 0.89 (0.10) & 0.45 (0.11) & $-$0.44 [$-$0.63, $-$0.24] & 0.81 (0.07) & 0.23 (0.14) \\
 & MOMENT + statistics & 0.81 (0.10) & 0.43 (0.10) & $-$0.39 [$-$0.58, $-$0.19] & 0.78 (0.07) & 0.23 (0.12) \\
 & Chronos-2 + statistics & 0.82 (0.10) & 0.47 (0.10) & $-$0.34 [$-$0.54, $-$0.14] & 0.80 (0.07) & 0.19 (0.09) \\
 & MantisV2, random & 0.86 (0.12) & 0.50 (0.11) & $-$0.36 [$-$0.59, $-$0.12] & 0.82 (0.07) & 0.24 (0.12) \\
 & MOMENT, random & 0.41 (0.10) & 0.27 (0.04) & $-$0.15 [$-$0.28, $-$0.01] & 0.61 (0.04) & 0.15 (0.12) \\
 & Chronos-2, random & 0.59 (0.14) & 0.31 (0.08) & $-$0.28 [$-$0.53, $-$0.03] & 0.69 (0.08) & 0.20 (0.13) \\
\bottomrule
\end{tabular*}

\end{table}

\end{document}